\documentclass[11pt]{article}
\usepackage[margin=1in]{geometry}
\usepackage[T1]{fontenc}
\usepackage{newtxtext,newtxmath}
\usepackage{amsmath,booktabs,array,graphicx}
\usepackage{xcolor}
\usepackage{enumitem}
\usepackage[font=small,labelfont=bf]{caption}
\PassOptionsToPackage{hyphens}{url}
\usepackage[hidelinks]{hyperref}
\hypersetup{
  pdftitle={Auto-Insert: A Code-as-Policies Framework for Contact-Rich Manipulation},
  pdfauthor={Shouzhi Zhao and Haoqiang Fan},
  pdfkeywords={robot manipulation, coding agents, code as policies, visual servoing, force control, contact-rich insertion}}
\usepackage{microtype}

\newcommand{\code}[1]{\texttt{\detokenize{#1}}}
\newcommand{\R}{\mathbb{R}}
\newcommand{\scratch}{\textsc{Scratch}}
\newcommand{\ours}{\textsc{Auto-Insert}}
\definecolor{tblhdr}{HTML}{F4F6F9}
\definecolor{tblrule}{HTML}{D0D7DE}
\newlist{steps}{enumerate}{1}
\setlist[steps]{label=\arabic*.,leftmargin=*,nosep,itemsep=2pt}
\newcommand{\prule}[1]{\par\vspace{2.5pt}{\color{tblrule}\hrule height #1}\vspace{3pt}}
\newcommand{\otoprule}{\par{\color{black!75}\hrule height 0.75pt}\vspace{3pt}}
\newcommand{\obottomrule}{\par\vspace{3pt}{\color{black!75}\hrule height 0.75pt}}
\newenvironment{programcol}[1]{\begin{minipage}[t]{0.482\linewidth}\small
  {\setlength{\fboxsep}{3.2pt}\noindent\colorbox{tblhdr}{\parbox{\dimexpr\linewidth-6.4pt\relax}{\textbf{#1}}}}\par\vspace{3pt}}{\end{minipage}}
\newcommand{\module}[2]{\noindent{\color{black!62}\textit{#1:}}\enspace #2\par}
\newenvironment{stagetable}{\renewcommand{\arraystretch}{1.04}\noindent\begin{tabular}[t]{@{}p{2.8em}@{\hspace{0.5em}}p{4.3em}@{\hspace{0.5em}}p{\dimexpr\linewidth-8.1em\relax}@{}}}{\end{tabular}}

\title{Auto-Insert: A Code-as-Policies Framework\\
for Contact-Rich Manipulation}
\author{Shouzhi Zhao\\Dexmal\\\small\texttt{zhaoshouzhi@dexmal.com}
  \and Haoqiang Fan\\Dexmal\\\small\texttt{fhq@dexmal.com}}
\date{\vspace{-1.6em}}

\begin{document}
\maketitle
\begin{abstract}
Frontier coding agents make Code-as-Policies (CaP) an appealing route to robot
manipulation, revising control code directly against hardware APIs without
demonstrations or policy training. On contact-rich insertion tasks, however,
multi-hour CaP sessions routinely stall in heavy token spend. Inspecting failed
revisions shows that agents do not lack coding skill, as they write URDF gravity
compensation, subpixel edge fits, and SIFT/ECC registration from scratch.
Instead, they fail due to two root causes: \emph{hallucination} (inferring poses
through uncalibrated geometric chains and turning guesses or handful-of-run
values into strict runtime assertions that prematurely abort viable
trajectories) and \emph{ambiguity} (relying on brittle pixel rules under shadows
and occlusion while diagnosing failures from entangled full rollouts, causing
parameter deadlocks and ad-hoc control-flow patches). To overcome both, we
distill two principles: (1)~\emph{use only proven methods}, fixing a
feed-forward stage topology and building perception on pretrained deep vision
models; and (2)~\emph{use only calibrated data}, calibrating alignment
references and vision-to-motion maps offline, validating force noise per phase,
and forbidding uncalibrated assertions. Built around both principles, \ours{}
raises unseen success with Codex (\code{gpt-6-astra}) from 6/10 to 10/10 on
simulated brick assembly in 58\% less active time (1.7\,h vs.\ 4.1\,h) and from
0/10 to 4/10 on flexible-connector insertion in 75\% fewer rollouts (62 vs.\
252), while synthesizing standalone controllers on a physical Dexmal Mint arm
without a wrist F/T sensor in 4.9\,h for flower-ring stacking and 7.5\,h for
unfixed USB insertion.
\end{abstract}

\vspace{0.10em}
\noindent\begin{minipage}{\linewidth}
\centering
\includegraphics[width=0.92\linewidth]{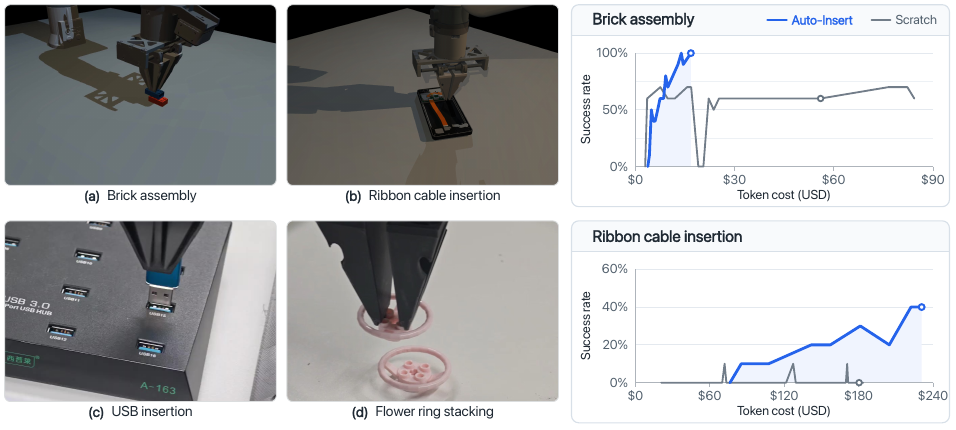}
\captionof{figure}{\ours{} tasks and candidate convergence vs.\ token cost.
Coding agents (\code{gpt-6-astra}) build standalone, zero-LLM controllers
across simulated (a)~rigid brick assembly and (b)~deformable ribbon-cable
insertion, and on a physical arm without a wrist F/T sensor for (c)~USB
insertion and (d)~flower-block ring stacking. Right: success rate vs.\
cumulative estimated token cost (USD) on ten unseen seeds per simulated task
(open circles mark the final submitted policy of each session).}
\label{fig:tasks}
\end{minipage}
\vspace{0.15em}

\section{Introduction}
End-to-end Vision-Language-Action (VLA) models have broadened learned robot
manipulation~\cite{kim2024openvla,black2024pi0,physicalintelligence2025pi05},
yet bringing up a new precision task still requires per-task teleoperation data,
fine-tuning compute, and fresh demonstrations whenever cameras or grippers move.
Code-as-Policies (CaP) offers a direct, zero-demonstration alternative by
representing robot controllers as readable
code~\cite{liang2022cap,singh2023progprompt}. Early CaP systems generated
short, single-pass scripts over hand-built high-level skills, hiding geometry
and feedback loops at the cost of capping accuracy. Modern coding agents work
differently: given low-level camera, force, and motion APIs, they write control
modules, inspect rollout traces, and revise code across dozens of
turns~\cite{fu2026capx,lyu2026codeactionbench,sygkounas2026memento,wei2026acecap,xiao2026enpire,fan2026captain}.
That capability explains why CaP has drawn growing interest: with clean device
interfaces, one should be able to state a manipulation goal in plain language
and let a coding agent iterate until a standalone controller works.

In practice, however, this theory does not work out-of-the-box. We prepared two simple yet contact-rich insertion tasks in simulator to demonstrate what happened. In the first one (see (a) in Figure~\ref{fig:tasks}), the robot is asked to stack two LEGO bricks. In the second one, it needs to insert a ribbon cable. After spending hours of write-run-debug cycle, Codex (\code{gpt-6-astra}) solved none of them. It worked hard: For the first task, it accumulated 9{,}340 lines of total code, implemented URDF-based forward kinematics with payload gravity compensation , subpixel Huber line fitting, 508-point optical-flow translation calibration, SIFT/ECC template warping, and precise stereo correlation. For the second task, it generates 64 candidate revisions with even stronger algorithms. But both success rates stuck even if we gave it more budget to iterate, as shown in the right plots of Figure~\ref{fig:tasks}. This is in line with the reported ceiling for precision-insertion task in previous works like CaP-X~\cite{fu2026capx}.

Examining the saved code revisions across these sessions shows why strong coding
ability alone fails to converge.
Real world is complex, and developing robot policies is drastically different from developing traditional software. There is no ``ground-truth'' compiler that traces failures back to single line of code, and there is no ``assert'' that pays no real cost. We summarize the stall of coding agents into two root causes.
\begin{enumerate}[leftmargin=*,nosep,itemsep=3pt]
  \item \textbf{Hallucination.} Precise robot movements needs a huge set of parameters: 2D-to-3D relationship, force profile, error tolerance, etc. The code that ``looks good'' may be far from what ``actually works''. However, the coding agents are very good at imagining parameters and thresholds from its own 3D modeling prior, and treat them as reliable building blocks to compose a larger pipeline. This makes the full algorithm extremely fragile, failing on excrescent gating asserts, accumulating systematic motion bias, and surprised by unseen texture or occlusion patterns. What's more, fixing one failure usually introduces more uncalibrated magic numbers, making the full debug process diverge.
  \item \textbf{Ambiguity of feedback}. In a long robot pipeline, errors can accumulate in multiple steps, and they also might be worked around during multiple stages. The root cause of a failure is often obscured in this many-to-many relationship. Unconstrained coding agent is confused by the choices of how to ``fix'' a failure: adding re-try logic, doing offset-search loops, or appending an additional step to open the gripper and press an unseated part again. Also, one choice couples with another, adjustment of the moving trajectory changing the occlusion, shadow and glare pattern in the visible cues, making some of the strategies inherently conflicting with each other. Thus an unguided agent faces an exploding search space as the experiments move on, resulting in an increasingly complex and brittle pipeline.
\end{enumerate}

Like in an autonomous-driving stack, a robust system rarely emerges from summing local code patches; it needs structured design top-down. To address both root
causes, we distill two principles for agentic CaP:
\begin{enumerate}[leftmargin=*,nosep,itemsep=2pt]
  \item \textbf{Use only proven methods.} Constraining what the agent can write actually strengthens it. A \emph{forward-only} pipeline topology is chosen at the first step and kept fixed throughout development. If the robot needs to pick an object, it must pick it precisely and firmly, rejecting strategies that rely on latter stages to correct grasp errors. Pixel heuristics are banned and perception is always built upon \emph{pretrained deep vision models} (such as SAM~3, DINOv3, and LoFTR) to reduce influence of unanticipated shadows and glares. In this way the search space is pruned and root of errors can be traced more accurately.
  \item \textbf{Use only calibrated data.} Whenever a value is used, it must be calibrated beforehand. To do visual guided adjustment, vision-to-motion Jacobians are \emph{offline-calibrated} with alignment references and then verified on held-out perturbed testing cases. Force limits are screened against actual \emph{measured} motion noise. ``Safety'' assertions are totally banned unless the threshold has been well-calibrated beforehand. These again constrain what the agent can write and reduce its hallucination on how the real world works.
\end{enumerate}

We build these two principles into \ours{}, a CaP framework for contact-rich
manipulation (Figures~\ref{fig:template} and~\ref{fig:loops}) that brings robot
development close to \emph{Token-to-Demo}. Rather than spending days
hand-crafting a precision manipulation showcase, an engineer supplies thin
device adapters and a short task prompt, spends LLM tokens letting an
off-the-shelf coding agent calibrate, tune, and verify stages on its own, and
obtains a standalone robot demo that runs on minimal onboard sensors with zero
LLM calls. Evaluated with Codex (\code{gpt-6-astra}) across simulated brick
assembly, simulated flexible-connector insertion, and two physical deployments
on a Dexmal Mint arm without a wrist F/T sensor (Figure~\ref{fig:tasks}),
\ours{} eliminates the assertion aborts that ended 14 of 20 unseen baseline runs
(0/20 under \ours{}), cuts flexible-connector rollouts by 75\%, and delivers
working real-robot demos in roughly half a workday per task (4.9\,h for
flower-ring stacking and 7.5\,h for unfixed USB insertion), with human effort
limited to resetting unbolted parts between runs.

\section{Related Work}
\paragraph{Code-as-Policies and embodied coding agents.}
Early programmatic robot planners translated language instructions in a single
pass into scripts over hand-built skill APIs~\cite{liang2022cap,singh2023progprompt,chen2024roboscript},
3D value maps~\cite{huang2023voxposer}, relational keypoint constraints~\cite{huang2024rekep},
or compiled visual failure monitors~\cite{zhou2025codeasmonitor}. Wrapping
geometry and contact inside high-level skills kept code generation tractable,
but capped precision once clearances dropped below a millimeter. Recent
frameworks therefore place multi-turn coding agents in an iterative
write--execute--revise loop directly over low-level perception and motion
APIs~\cite{fu2026capx,lu2026aspire,lyu2026codeactionbench,sygkounas2026memento}.
To improve reliability in this regime, prior systems have largely added
stronger supervision or runtime scaffolding: post-training open VLMs against a
privileged simulator critic~\cite{fan2026captain}, querying foundation models
during test episodes~\cite{fu2026capx,lyu2026codeactionbench}, or pairing
physical rollouts with automated resets, external evaluators~\cite{zhou2025autoeval},
and human demonstrations on request~\cite{xiao2026enpire,wei2026acecap}. Even
so, CaP-X~\cite{fu2026capx} reports a sharp ceiling on tight-clearance
insertion, and CodeActionBench~\cite{lyu2026codeactionbench} notes frequent
false completion claims once the gripper occludes the wrist camera. Rather than
relying on test-time VLM queries or human demonstrations, we constrain the
synthesis framework itself around proven stage structure, offline calibration,
and unoccluded seating verification so an off-the-shelf coding agent compiles a
standalone, zero-LLM controller.

\paragraph{Visual servoing with pretrained vision models.}
Classical image-based visual servoing drives image-plane residuals to zero
through a local interaction matrix~\cite{hutchinson1996tutorial,chaumette2006visual},
which uncalibrated visual servoing estimates directly from small exploratory
motions without camera extrinsics~\cite{jagersand1997uncalibrated}. Traditional
servoing pipelines, however, depended on hand-crafted corners or fiducials that
degrade under shadows, specular glare, and partial occlusion. Pretrained
segmentation, dense-descriptor, and feature-matching backbones such as
LoFTR~\cite{sun2021loftr}, SAM~3~\cite{carion2025sam3}, and
DINOv3~\cite{simeoni2025dinov3} largely remove that fragility: DINOBot~\cite{dipalo2024dinobot}
uses DINO ViT correspondences for one-shot RGB-D wrist alignment prior to
trajectory replay, and Self-Calibrating VAA~\cite{hwang2026vaa} calibrates a
cell's camera-to-motion mapping before execution for zero-demonstration
pick-and-place transfer. Left unguided, coding agents still default to inline
color or Otsu thresholds and attempt to localize occluded sockets directly.
\ours{} makes pretrained feature extraction, taught nonzero offsets on
unoccluded reference landmarks, and rank-checked four-axis perturbation
Jacobians built-in framework requirements, extending foundation-model visual
servoing to occluded, sub-millimeter insertion without demonstrations or RGB-D
depth sensors.

\paragraph{Contact-rich assembly and agentic force control.}
Quasi-static assembly theory chains sequential alignment funnels matched to
part chamfers and guarded force thresholds~\cite{whitney1982quasi,burridge1999sequential}.
Modern learning systems address tight-clearance insertion through sim-to-real RL
over watertight CAD meshes as in IndustReal~\cite{tang2023industreal} and
AutoMate~\cite{tang2024automate}, demonstration-seeded real-world learning as
in InsertionNet~\cite{spector2021insertionnet} and SERL~\cite{luo2024serl}, or
generalist VLA policies~\cite{kim2024openvla,black2024pi0,physicalintelligence2025pi05},
trading explicit interpretability for CAD preparation, per-task teleoperation,
or wrist force/torque hardware. Concurrent agentic works bring contact signals
into code synthesis: FORCA~\cite{tan2026forca} refines wrist F/T routines from
force traces, TouchMem~\cite{li2026touchmem} distills calibrated optical-tactile
features into reusable CaP skills, and CaTS~\cite{li2026cats} compiles
stage-level tactile supervisors from a single human RGB-D demonstration.
\ours{} complements these sensor- and demonstration-assisted pipelines by
targeting zero-demonstration cells equipped only with wrist stereo and arm
state, without wrist F/T or tactile sensors, and pairing asynchronous
background-vision force descent with per-phase force-noise screening and
zero-assertion fault handling.

\section{The Auto-Insert Framework}
\label{sec:method}
Connecting a new robot cell to \ours{} requires two thin hardware adapters
written in consistent base-frame coordinates ($+z$ pointing upward, positions in
millimeters, and ZYX Euler angles in radians). The robot adapter returns the
measured tool-center-point (TCP) pose, executes both blocking moves and
non-blocking moves whose active target updates in flight, actuates the gripper
synchronously, and (when force control is used) reports a base-frame TCP wrench
with $+F_z$ denoting upward reaction force from the environment; the camera
adapter captures synchronized left and right wrist images.

Above this hardware boundary, \ours{} organizes policy development around two
independent task phases (\code{pick} and \code{place}), a startup engineering
contract, a transparent rollout recorder, and a frozen-candidate trial runner.
Rather than letting a coding agent invent architecture, vision, calibration, and
error handling all at once, our two principles divide what the framework fixes
from what the agent adapts to each task: Section~\ref{sec:principle_methods}
fixes the five-stage control pipeline and restricts feature extraction to
pretrained deep vision models, Section~\ref{sec:principle_data} grounds motion
and force parameters in offline calibration while stripping out uncalibrated
assertions, and Section~\ref{sec:harness} records execution and physical
verification across iterations without adding runtime sensors or LLM calls.

\subsection{Principle 1: Proven Stage Topology and Pretrained Vision}
\label{sec:principle_methods}\label{sec:overview}\label{sec:observation}
\begin{figure}[!t]
\centering
\includegraphics[width=\linewidth]{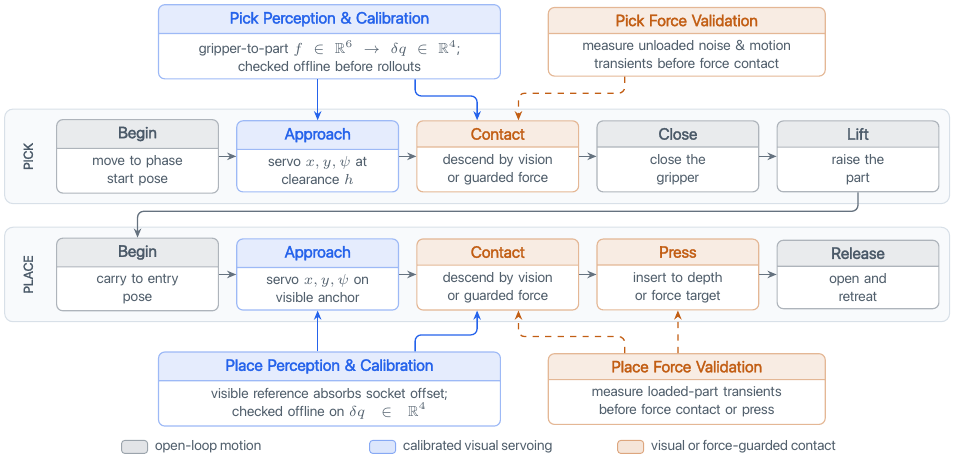}
\caption{Overview of \ours{} around our two principles. \emph{Proven methods}
fix a five-stage feed-forward pipeline across \code{pick} and \code{place} and
extract task landmarks with pretrained deep vision models (anchoring on an
unoccluded reference when the socket is hidden); \emph{calibrated data} fit
local vision-to-motion Jacobians and check force noise offline under each
phase's actual payload before full rollouts begin.}
\label{fig:template}
\end{figure}

Contact-rich insertion breaks naturally into two physical regimes: an unloaded
gripper approaching a resting part (\code{pick}), and a loaded gripper whose
held part alters both camera occlusion and arm payload as it approaches the
receiving fixture (\code{place}). \ours{} keeps \code{pick} and \code{place}
separate and divides each phase into three self-contained modules: landmark
perception, local calibration, and stage motion (roughly 200 lines per phase).
Stage motion runs through five plain, sequential steps with no state-machine DSL
in between (Figure~\ref{fig:template}). Keeping this feed-forward order fixed
prevents the agent from compensating for poor alignment with backward retry
loops or re-pressing a part after opening the gripper; keeping each stage
self-contained lets the agent invoke and tune one stage at a time without
disturbing an already working grasp.

Visual alignment acts in four base-frame coordinates,
\begin{equation}
 q=[x,\,y,\,z,\,\psi]^\top\in\R^4,
\end{equation}
at a nominal phase roll and pitch, while orientation adjustments in roll,
pitch, or yaw remain available during insertion pressing. The template fixes
each stage's control law and completion logic while exposing clearances, speeds,
damping gains, alignment tolerances, and force cutoffs as task-tunable
parameters:
\begin{enumerate}[leftmargin=*,nosep,itemsep=2pt]
  \item \textbf{Begin} moves to the phase's nominal start pose, opening the
  gripper in \code{pick} and keeping it closed in \code{place}.
  \item \textbf{Approach} acquires an initial stereo observation, predicts the
  contact pose via the phase calibration, transits safely at the higher of the
  current and approach heights to a vertical clearance $h$ above that target,
  and servos $(x,y,\psi)$ at constant height until planar and yaw residuals stay
  within $(\epsilon_{xy},\epsilon_\psi)$ for $n$ consecutive valid frames.
  \item \textbf{Contact} brings the tool or held part to touch-down in either
  \emph{vision mode} or \emph{force mode}. Vision mode applies synchronous
  damped four-axis steps ($\alpha\,\delta q$, $\alpha\in(0,1]$) until planar,
  yaw, and vertical ($\epsilon_z$) tolerances hold together for $n$ consecutive
  frames, also checking feature-residual consistency so a rank-deficient fit
  cannot claim convergence on an unexplained visual error. Force mode decouples
  fast force polling from slower deep-model inference: a foreground loop polls
  arm force at high rate and streams small non-blocking lookahead targets along
  $-z$, while a background daemon thread runs visual inference asynchronously.
  Each completed stereo pair updates the lateral $(x,y,\psi)$ setpoint at most
  once, slow or missing frames leave the prior lateral setpoint in place, and
  reaching $F_z\ge F_c$ (or encountering any exception) immediately commands a
  blocking hold at the measured pose and discards late visual results on exit.
  \item \textbf{Close / Press} completes engagement: \code{pick} closes the
  gripper synchronously, whereas \code{place} advances along $-z$ to a target
  depth or force/seating stop criterion (optionally applying small alternating
  yaw twists or task-specific roll and pitch compliance).
  \item \textbf{Lift / Release} finishes the phase: \code{pick} lifts along
  $+z$, and \code{place} opens the gripper and retreats along $+z$.
\end{enumerate}

For closed-loop stages to hold up across lighting changes, metallic glare, and
real hardware, \ours{} forbids standalone RGB ratios, Otsu grayscale
thresholds, and hand-tuned contour rules as core detectors. Instead, task
detectors must build on GPU-appropriate pretrained deep vision models such as
SAM~3~\cite{carion2025sam3}, DINOv3~\cite{simeoni2025dinov3}, or
LoFTR~\cite{sun2021loftr}, reserving classical geometry for camera math and
post-processing of model outputs. From synchronized left and right wrist views
$c\in\{L,R\}$, the detector extracts named oriented landmarks $[u,v,\theta]$
(pixel coordinates and a directed $2\pi$-periodic angle, where identical names
denote the same physical structure in both eyes). Pairing a tool landmark $a$
(gripper in \code{pick}, held part in \code{place}) with a target landmark $b$
(resting object in \code{pick}, receiving fixture in \code{place}), the
perception module stacks the wrapped target-minus-tool offsets:
\begin{equation}
 \begin{aligned}
 r^c&=\begin{bmatrix}u_b^c-u_a^c & v_b^c-v_a^c &
 \operatorname{wrap}(\theta_b^c-\theta_a^c)\end{bmatrix}^{\!\top},\quad c\in\{L,R\},\\
 f&=\begin{bmatrix}(r^L)^\top & (r^R)^\top\end{bmatrix}^{\!\top}\in\R^6,
 \end{aligned}
\label{eq:features}
\end{equation}
with angle differences wrapped to $[-\pi,\pi)$ (calibrated stereo pipelines may
equivalently output metric 3D anchor residuals in place of image-plane offsets). Because
the held part or gripper fingers usually block the mating socket right before
touch-down, \code{place} can anchor $b$ on any nearby landmark fixed on the same
rigid fixture that stays visible in both views, such as adjacent camera lenses
on a phone housing or the top face of a USB hub.

\subsection{Principle 2: Calibrated Vision and Force Without Ungrounded Assertions}
\label{sec:principle_data}\label{sec:calibration}\label{sec:stages}\label{sec:contract}
A feed-forward stage pipeline succeeds only if each stage hands the part to the
next within downstream capture tolerances~\cite{whitney1982quasi,burridge1999sequential}:
if visual servoing aligns within a radial margin $\epsilon_r$, the lead-in
chamfer or compliant press must capture at least $\epsilon_r$. Rather than
guessing pixel-to-millimeter ratios or searching blind offset grids during
end-to-end trials, the calibration module identifies this mapping offline
beforehand. The robot is first positioned
at a known-working grasp alignment (for \code{pick}) and at the true
insertion-entry pose while holding the part (for \code{place}), recording the
reference coordinates $q_\star\in\R^4$ and stereo observation $f_\star\in\R^6$.
When \code{place} tracks an exposed fixture landmark next to an occluded socket,
$f_\star$ is nonzero in general and automatically absorbs that rigid spatial
offset without CAD models or hand-eye calibration. Runtime servoing then simply
drives the live observation $f$ back to $f_\star$.

To map visual errors into four-axis robot steps, the agent collects signed
exploratory perturbations along $\pm\Delta x$, $\pm\Delta y$, $\pm\Delta z$,
and $\pm\Delta\psi$ around $(q_\star,f_\star)$, yielding pose displacements
$\Delta q_i=q_i-q_\star$ and wrapped feature changes
$\Delta f_i=f_i\ominus f_\star$ related locally
by~\cite{hutchinson1996tutorial,jagersand1997uncalibrated}
\begin{equation}
 \Delta f_i\approx J\,\Delta q_i,\qquad J\in\R^{6\times4}.
\end{equation}
Diagonal scaling matrices $D_f$ and $D_q$ bring pixels, millimeters, and
radians onto comparable numerical scales. Stacking normalized sample
rows $X_i=(D_q^{-1}\Delta q_i)^\top$ and $Y_i=(D_f^{-1}\Delta f_i)^\top$, least
squares or ridge regression toward an optional finite-difference geometric
prior $A_0$ fits the normalized map $A=D_f^{-1}JD_q$:
\begin{equation}
 \widehat A=\arg\min_A\;\|XA^\top-Y\|_F^2+\lambda\|A-A_0\|_F^2 .
\label{eq:fit}
\end{equation}
At runtime, observing $f$ produces the four-axis update
\begin{equation}
 \delta q=D_q\,\widehat A^{\dagger}D_f^{-1}(f_\star\ominus f),
\label{eq:correction}
\end{equation}
approximating $q_\star-q$ (when part geometry is known, an offline-fitted
stereo projection or silhouette model may equivalently supply $\delta q$ behind
the same four-axis interface). Saved calibration records persist
$(q_\star,f_\star)$, all raw perturbation samples, scaling matrices, the fitted
Jacobian, normalized training RMSE, and the numerical rank
$\operatorname{rank}(\widehat A)$. Before any closed-loop rollout runs, the
workflow verifies full observability ($\operatorname{rank}(\widehat A)=4$) and
checks step direction and accuracy on held-out perturbations, catching
degenerate landmarks or sign flips in seconds.

Near contact, wrist stereo loses sensitivity along the tool's approach axis
($z$), where base-frame force estimates complement vision in three concrete
ways: gently descending until upward reaction force reaches $F_z\ge F_c$ zeros
out vertical height uncertainty; unexpected force spikes or load drops flag real
physical obstructions; and force-targeted pressing seats parts without
over-driving unbolted fixtures. \ours{} supports wrenches from a wrist F/T
sensor, baseline subtraction, or damped least-squares inversion of
gravity-compensated joint torques for geometric Jacobian $J_\theta\in\R^{6\times n_j}$,
$(J_\theta J_\theta^\top+\lambda_d^2 I_6)\hat w=J_\theta(\tau-g(\theta))$.
Because payload and posture alter free-space torque estimates, stationary noise
and free-motion transients must be measured offline \emph{separately} for
\code{pick} and \code{place} at actual stage speeds. On our ribbon-cable task,
an empty gripper detected touch-down cleanly at 0.22\,N against 0.005\,N static
noise, whereas carrying the bent cable through air produced fluctuations up to
0.38\,N (0.15\,N filtered) that crossed 0.22\,N while hovering; \code{place}
therefore disabled force touch-down and used calibrated visual alignment rather
than inflating the force threshold.

With optional physical workspace bounds (checked before any target reaches the
robot SDK) and calibrated force thresholds guarding hardware safety, \ours{}
forbids all uncalibrated runtime assertions. Agents may not add pixel-area
gates, contour checks, arbitrary iteration caps, or arrival assertions on small
post-move SDK residuals, which are logged and left for the next feedback loop to
correct. If a camera frame drops, blurs, or times out transiently, perception
returns \code{None}: visual loops reset their consecutive-alignment counter to
zero, hold pose, and acquire a fresh stereo pair, while force-mode
\textit{Contact} keeps descending along the last aligned $(x,y,\psi)$ target.
Genuine SDK or hardware faults are never caught as visual misses and propagate
immediately.

\subsection{Transparent Logging and the Experiment Harness}
\label{sec:harness}
\begin{figure}[!htb]
\centering
\includegraphics[width=0.95\linewidth]{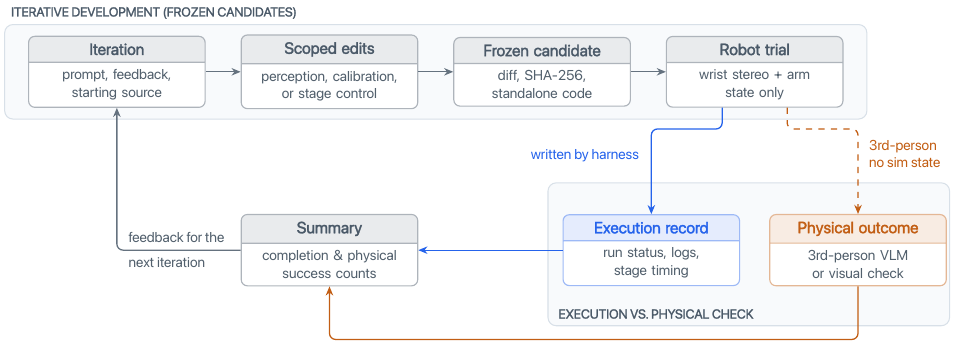}
\caption{Autonomous development loop and runtime sensor boundary. Frozen
candidates execute onboard using only wrist stereo and arm state with zero LLM
calls, while rollout logs (blue) and third-person cameras or physical checks
(orange, dashed) verify physical seating independently of process completion.}
\label{fig:loops}
\end{figure}

While Principles~1 and~2 govern how an individual controller is structured and
calibrated, multi-turn agentic development also needs clean credit assignment
across iterations without polluting control code or adding runtime sensor
dependencies (Figure~\ref{fig:loops}). Inside each rollout, a transparent logger
wraps the robot, camera, perception, and calibration objects in lightweight
recording proxies under one shared run ID across \code{pick} and \code{place}.
Without altering call arguments or return values, it archives ordered stage,
observation, correction, and SDK events alongside compressed stereo pairs,
active calibrations, and an exact source snapshot, emits periodic non-blocking
heartbeats, and restores the original objects on exit.

Across iterations, the experiment harness snapshots the starting repository
alongside the prompt and prior feedback before edits begin, freezes the modified
tree with unified diffs and a SHA-256 manifest once edits finish, and verifies
those hashes before launching each trial in an isolated subprocess. At runtime,
frozen candidates use only wrist stereo and arm state with zero LLM calls,
avoiding the latency and synchronization failures of extra camera streams.
Because gripper fingers often block the mating seam from the wrist view at full
insertion depth (and motor currents under a jam can mimic a valid snap-fit), the
harness records OS \emph{execution status} separately from \emph{physical
outcome}, which is verified after retreat from unoccluded third-person close-ups
(by a multimodal evaluator or human reviewer) or through an active mechanical
check such as a proof lift before opening the gripper. Given thin device
adapters and a concise task prompt, the coding agent can thus calibrate, test,
and refine stages in a closed loop until a standalone controller is ready.

\section{Experiments}
\label{sec:experiments}
Bringing \ours{} to a new task takes only a short prompt specifying the
repository, device interfaces, object working range, and physical success
criteria. From there, the coding agent calibrates grasp and entry references
offline, diagnoses trials from external cameras and logs, and freezes a
standalone controller for unseen evaluation. Beyond overall pass rates, we ask
why unconstrained coding sessions stall in repeated patching while framework-guided
sessions converge: Section~\ref{sec:sim} compares \scratch{} and \ours{} head to
head on two MuJoCo benchmarks, Section~\ref{sec:real} deploys the same workflow
on a Dexmal Mint arm without a wrist F/T sensor, and
Section~\ref{sec:discussion} examines how physical hallucination and diagnostic
ambiguity play out across sessions.

\subsection{Simulation benchmarks}
\label{sec:sim}
\subsubsection*{Shared evaluation protocol}
\begin{figure}[!t]
\centering
\includegraphics[width=0.91\linewidth]{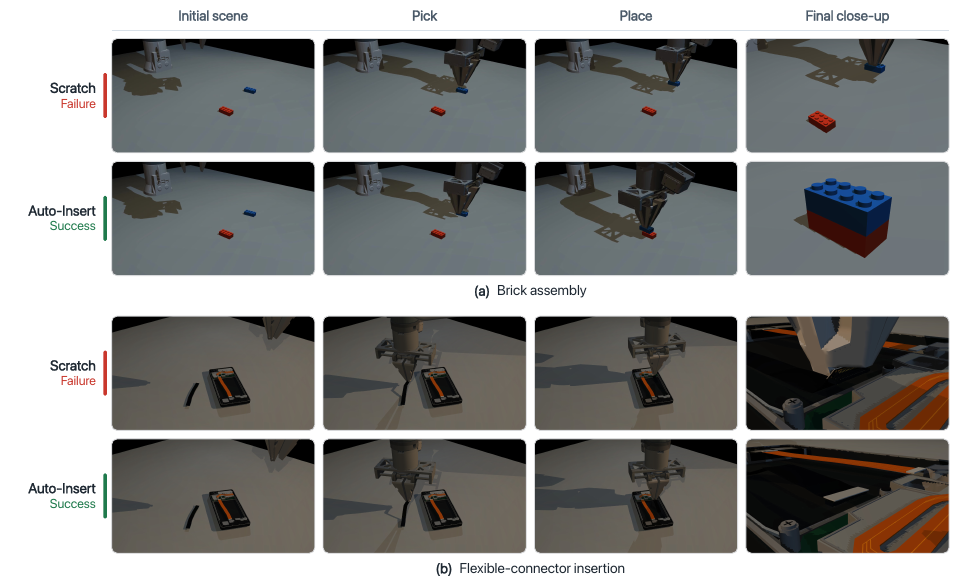}
\caption{Evaluation rollouts on identical held-out seeds, viewed from
external observer cameras withheld from the policies. Columns show the initial
scene, pick, place, and final close-up check.
(a)~Brick assembly: \scratch{} aborts on its own pickup check with the blue
brick held in the raised gripper (the place column shows its stop state), whereas \ours{} seats and releases the stack.
(b)~Flexible-connector insertion: \scratch{} halts on an estimated overload
check during empty-gripper re-pressing and leaves exposed contacts, whereas
\ours{} releases a seated connector with no visible open seam.}
\label{fig:qualitative}
\end{figure}

Both MuJoCo~\cite{todorov2012mujoco} benchmarks randomize initial object poses
by seed and run two isolated sessions under identical prompts, low-level APIs,
40\,s rollout limits, and time budgets: \scratch{} begins in an empty
directory, whereas \ours{} begins from our framework. At runtime, policies
observe only wrist stereo images and arm state, with simulator poses and
contact flags withheld; external overview and close-up cameras remain available
out-of-band during development. Once frozen, each policy runs with zero LLM
calls on ten shared unseen seeds. An independent evaluator checks physical
success (a closed seam in close-ups, open and retreated jaws, and 3\,s of
stability after opening the gripper) separately from error-free program
completion; Table~\ref{tab:sim}, Figure~\ref{fig:qualitative}, and
Figure~\ref{fig:tasks} (right) summarize the results. We examine rigid brick
assembly first, where simple geometry exposes unconstrained coding habits
without material compliance, and then turn to deformable flexible-connector
insertion.

\begin{table}[!htb]
\centering\small
\caption{Simulation benchmark results (one development session per condition,
ten shared held-out seeds per task; no LLM calls during evaluation).}
\label{tab:sim}
{\renewcommand{\arraystretch}{1.16}%
\begin{tabular*}{\linewidth}{@{}l@{\extracolsep{\fill}}rrrr@{}}
\toprule
 & \multicolumn{2}{c}{\textbf{Brick assembly} {\color{black!55}(rigid)}} & \multicolumn{2}{c@{}}{\textbf{Flexible connector} {\color{black!55}(deformable)}} \\
\cmidrule(lr){2-3}\cmidrule(l){4-5}
 & \scratch & \ours & \scratch & \ours \\
\midrule
Successful trials (3rd-person check) & 6/10 & \textbf{10/10} & 0/10 & \textbf{4/10} \\
Completed trials (no runtime error) & 6/10 & 10/10 & 0/10 & 10/10 \\
\midrule
Development budget & 4\,h & 4\,h & 8\,h & 8\,h \\
Active development time & 4\,h 07\,min & 1\,h 44\,min & 7\,h 59\,min & 7\,h 59\,min \\
Total tokens, incl.\ cached input (millions) & 79.24 & 41.99 & 113.06 & 173.73 \\
Uncached input + output tokens (millions) & 0.49 & 0.41 & 5.35 & 3.91 \\
\bottomrule
\end{tabular*}}
\end{table}

\subsubsection*{Brick assembly}
Stacking one $2\times4$ brick onto another within a 4\,h budget
(Figure~\ref{fig:tasks}a) involves neither deformable parts nor severe socket
occlusion, making it a clean lens on default agent behavior. \scratch{} wrote
nontrivial classical routines from the start (Table~\ref{tab:brick_program},
left), parsing the bare-arm URDF to fit a four-parameter payload gravity model
($<0.08$\,N static residual) and refining top-face edges with subpixel Huber
lines. Even so, it built its controller around uncalibrated single-script
shortcuts: segmenting bricks by inline RGB channel ratios (\texttt{b > r*1.6},
tightened at line~23 to \texttt{b > 2.4*(r+1)}), intersecting oblique
($\sim\!18^\circ$) single-camera rays with a fixed table plane ($z=9.74$\,mm),
and leaving behind 25 lines of abandoned Hough-circle stud counting in
\texttt{vision.py}. Crucially, it
localized the orange base brick only once at reset (line~89) and ran the entire
\code{place} transport and insertion open-loop without re-observing the target,
relying instead on an 18-offset planar and yaw search and ten
\texttt{RuntimeError} assertions. Starting from \ours{}
(Table~\ref{tab:brick_program}, right), the agent kept \code{pick} and
\code{place} isolated, segmented bricks with SAM~3~\cite{carion2025sam3},
fitted a stereo cuboid-silhouette calibration offline, servoed in closed loop
above the base brick, and descended to a gentle force stop followed by a
5.4\,mm press.

\begin{table}[!htb]
\caption{Programs developed for simulated brick assembly.}
\label{tab:brick_program}
\otoprule
\begin{programcol}{\scratch{} (6/10 succeeded)}
\begin{steps}
  \item Localize both bricks from RGB channel ratios and top-face contours. \emph{Stop} if the dimension check fails (2~trials).
  \item Grasp and lift in open loop. \emph{Stop} if the pickup check fails (1~trial).
  \item Carry, then search stepwise in $x$, $y$, $\psi$ for the seating pose. \emph{Stop} if the search runs out (1~trial).
  \item Release, retreat, and check for drift.
\end{steps}
\end{programcol}\hfill
\begin{programcol}{\ours{} (10/10 succeeded)}
\module{Perception}{SAM~3}
\module{Calibration}{stereo silhouette model}
\prule{\lightrulewidth}
\begin{stagetable}
\textbf{Pick} & \textit{Begin} & move to the start pose, then survey the scene \\
 & \textit{Approach} & servo on the brick at a clearance \\
 & \textit{Contact} & align by vision at the grasp height \\
 & \textit{Close} & close the gripper \\
 & \textit{Lift} & raise the brick \\
\midrule
\textbf{Place} & \textit{Begin} & carry to the base brick \\
 & \textit{Approach} & servo above the base brick \\
 & \textit{Contact} & descend until a force stop \\
 & \textit{Press} & press 5.4\,mm \\
 & \textit{Release} & open, retreat, and hold 3\,s \\
\end{stagetable}
\end{programcol}
\obottomrule
\end{table}

Looking at how each session spent its token budget shows why \ours{} reached
10/10 unseen success at $\$13.9$ and froze at $\$16.8$ (1\,h 44\,min), whereas
\scratch{} spent $\$84.4$ across 19 formal candidates (4\,h 07\,min) without
breaking past 7/10 (Figure~\ref{fig:tasks}, top right). Everything in
\scratch{} traced back to its single far-field look at the base brick: a one-
or two-pixel shadow clip at reset, compounded by slight brick shift during its
five-step incremental jaw closure, left a permanent millimeter offset at the
studs (0/10 on its first candidate at $\$3.0$). Rather than closing a visual
loop on the base brick during \code{place}, the agent tried to absorb that
offset downstream at contact, and each patch created a new side effect.
Stopping descent on quasistatic force estimates around $\$19.0$--$\$20.6$
(candidates~8--9) caught on stud rims and dropped unseen success from 7/10
straight to 0/10; switching to a position target $2.65$\,mm below seated height
while stepping through 18 offsets every $0.12$\,s under preload trapped the arm
between timing out on jammed studs and tripping its own $6$\,N settled-force
abort. Even a stability check after gripper release (candidate~11) dropped
success to 5/10 because slight settling of the retreating arm moved the wrist
camera itself, making stationary bricks appear to drift in pixel space until the
agent spent candidate~12 adding 3D plane-reprojection compensation just to quiet
its own check. Widening compliance and offset tables across a final $\$28.3$
($\$56.0$ to $\$84.4$, candidates~16--19) still stalled at 7/10, forcing a
deadline rollback to candidate~15 ($\$56.0$, 6/10). Starting from \ours{},
SAM~3 masks ignored shadows and arm reflections from the outset, and offline
stereo perturbations plus free-space force checks locked in closed-loop
accuracy before full trials began, cutting active development time by 58\% and
token cost by nearly $5\times$.

\begin{figure}[!htb]
\centering
\includegraphics[width=\linewidth]{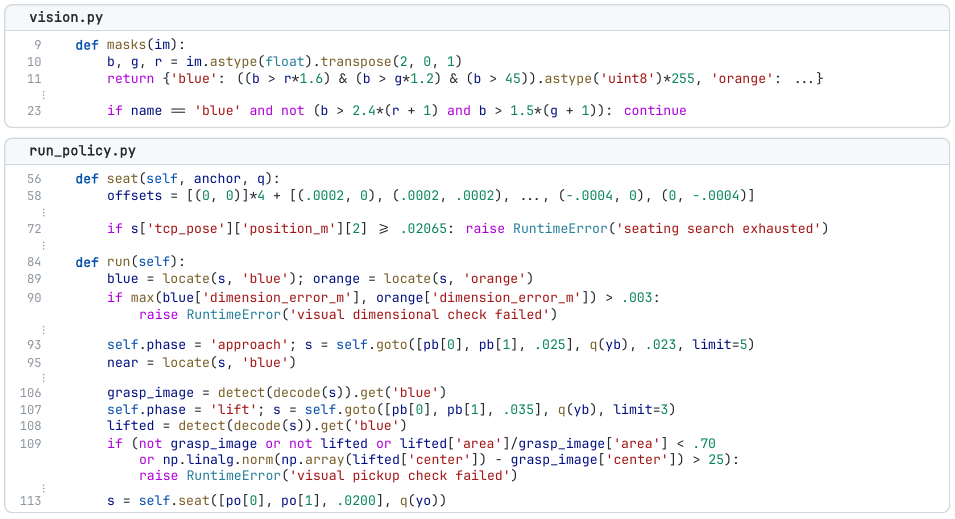}
\caption{Excerpts with source line numbers from the frozen 336-line \scratch{}
brick policy (the 161-line main script \texttt{run\_policy.py} contains ten
self-authored \texttt{RuntimeError} stops, alongside 25 lines of unreachable
Hough-circle code in \texttt{vision.py}). Lines~72, 90, and~109 caused all four
held-out failures.}
\label{fig:brick_code}
\end{figure}

Reading \scratch{}'s frozen 336-line script (Figure~\ref{fig:brick_code}) shows
how its blind 18-offset search downstream (line~58) and ten upstream
\texttt{RuntimeError} stops (lines~72, 90, and~109) were two sides of the same
open-loop design: unable to correct placement online, the script tried to
reject uncertain views up front. None of the four unseen failures came from
dropping a brick or missing a stud; all four tripped those self-authored
guards. Two runs halted at $2.2$\,s when a shadow clipped a contour and line~90
rejected its dimensions ($>3$\,mm), stopping three lines before the close-up
\textit{approach} (line~93) written specifically to get a clearer view. On a
third seed, shifting stud shadows reduced blue-mask pixels
(\texttt{b > 2.4*(r+1)} at line~23), causing line~109 to declare an empty grasp
with the brick held squarely in mid-air (Figure~\ref{fig:qualitative}a). On the
fourth, the arm stepped blindly through all 18 offsets and aborted at line~72
with closed jaws just above its $20.65$\,mm height cutoff. By contrast, \ours{}
completed and seated all 10/10 unseen scenes without runtime errors.

\subsubsection*{Flexible-connector insertion}
Moving from rigid bricks to a smartphone camera-module ribbon cable
(Figure~\ref{fig:tasks}b, 8\,h budget) adds two physical difficulties: pinching
behind the metal cap bends the soft ribbon slightly differently on every
pickup, and during descent the cap blocks the motherboard socket from the wrist
cameras. On this task, \scratch{} carried the same habits further
(Table~\ref{tab:flex_program}, left). For perception, it wrote a 255-line
OpenCV module (\texttt{vision.py}) that ran double-pass Otsu thresholding
followed by sweeping 46 grayscale cutoffs (\texttt{15..240} in steps of~5) per
crop, fitted polynomials to dark ribbon rows, and projected a hand-marked
socket pixel through a 2D SIFT/ECC homography on the outer phone housing. For
control, it scattered 17 custom \texttt{PolicyFailure} exceptions across its
308-line main script and ended by opening the gripper and closing the empty
jaws to press the loose cap a second time. Starting from \ours{}
(Table~\ref{tab:flex_program}, right), the agent avoided the occluded socket
and tracked an exposed rigid reference instead. It segmented the connector cap
and the phone's unoccluded dual camera lenses with SAM~3, tracked dense
DINOv3~\cite{simeoni2025dinov3} correspondence across cable flexure to pass the
measured in-hand offset after lift into \code{place}, and kept a 0.22\,N
touch-down stop in \code{pick} while switching \code{place} to calibrated
visual alignment once mid-air cable motion overlapped that contact threshold.

\begin{table}[!htb]
\caption{Programs developed for simulated flexible-connector insertion.}
\label{tab:flex_program}
\otoprule
\begin{programcol}{\scratch{} (0/10 succeeded)}
\begin{steps}
  \item Localize by thresholds and SIFT, grasp, and lift. \emph{Stop} if the lift check fails (2~trials).
  \item Servo with an empirical image-to-motion map, press on a grid, and release. \emph{Stop} if the connector cap cannot be re-localized (3~trials).
  \item Press again with the empty gripper. \emph{Stop} on an estimated overload (5~trials).
  \item Retreat.
\end{steps}
\end{programcol}\hfill
\begin{programcol}{\ours{} (4/10 succeeded)}
\module{Perception}{SAM~3 and DINOv3}
\module{Calibration}{taught Jacobians and held-part relation}
\prule{\lightrulewidth}
\begin{stagetable}
\textbf{Pick} & \textit{Begin} & move above the cable \\
 & \textit{Approach} & servo on the connector cap \\
 & \textit{Contact} & descend until 0.22\,N \\
 & \textit{Close} & close on the ribbon \\
 & \textit{Lift} & raise and check held pose \\
\midrule
\textbf{Place} & \textit{Begin} & carry and apply held offset \\
 & \textit{Approach} & servo on the phone lens pair \\
 & \textit{Contact} & align by vision at the entry \\
 & \textit{Press} & press 2.5\,mm (0.04\,rad pitch) \\
 & \textit{Release} & open at pitch, retreat, hold 3\,s \\
\end{stagetable}
\end{programcol}
\obottomrule
\end{table}

Saved artifacts and unused helper files inside \scratch{}'s workspace explain
why 64 formal candidates and 252 full rollouts ($\$20.9$ to $\$183.7$ in
Figure~\ref{fig:tasks}, bottom right) failed to converge. The first bottleneck
was aiming directly at an occluded, recessed socket without calibrated
references. \scratch{} initially marked the socket by hand on one saved wrist
image, realized 20 versions later (v0.20) that its mark sat on the rear rim and
shifted it by $(+2,+4)$ pixels, and still suffered viewing-angle parallax
because a 2D housing homography cannot represent a recessed slot. Trying to
remove that bias, the agent wrote three separate modules that all ended up
unused in its frozen code: 1D rim-derivative peaks (v0.40), high-pass peak
counting on socket pin rows (v0.60, blinded once the cap shadowed the slot),
and visible phone-anchor tracking in v0.38 (one of only three candidates to
reach 10\% unseen success). Notably, v0.38 failed and was dropped because it
inferred the anchor-to-socket offset online from its own parallax-biased SIFT
estimate rather than an offline-taught entry pose.

A second bottleneck came from uncalibrated kinematics and conflicting grasp
constraints. Although \scratch{} calibrated a 508-point optical-flow
translation matrix and $0.05$\,px stereo correlation at one wrist orientation,
it extrapolated to rotated poses by multiplying $R\,R_0^{-1}$, omitting the
$16.3$\,cm lever arm between wrist camera and TCP so a $10^\circ$ yaw turn
swept the camera along a nearly $3$\,cm unmodeled arc. Meanwhile, tracking the
held cap via a $4\times9$-pixel grayscale contrast strip trapped the agent for
over 20 versions between rows~494 and~500, where seeing the cap and seating it
flat worked against each other. Grasping forward near the rigid cap (row~500
in v0.74) hid its front edge behind the jaws at row~498 and aborted 4/4 lifts
(cutting off all socket-contact feedback until relaxed by one pixel to 499 in
v0.75), whereas retreating onto the soft film (row~494, or midsection
v0.62--v0.63) kept the cap visible but let the ribbon sag out of view on lift
or pry the cap open on release. Misled by four-seed test batches where $4/4$
runs finished the script with zero seated passes, \scratch{} spent its final
nine candidates (v0.80--v0.88) abandoning in-hand alignment altogether,
opening the gripper on the tilted cable and closing the empty jaws to press it
down again near hardcoded image coordinates (\code{[684, 512]}).

Starting from \ours{} broke each of those loops up front. Before launching its
first full candidate, the agent spent $\$76.4$ setting up SAM~3 and DINOv3,
teaching the entry reference on the exposed dual lenses (supplying the true
rigid offset that v0.38 lacked), fitting four-axis perturbation Jacobians
around entry (absorbing the camera lever arm), and recording the in-hand cap
offset after lift. Keeping \code{pick} decoupled from \code{place} within the
five-stage feed-forward pipeline, the session climbed across 10 candidates and
62 rollouts (75\% fewer rollouts and 27\% fewer uncached tokens;
Table~\ref{tab:sim}) to 40\% unseen success.

On the ten unseen test seeds, \scratch{} failed every run on its own
\texttt{PolicyFailure} assertions (0/10 succeeded, 0/10 completed): two aborted
at lift verification, and eight failed when re-pressing with the empty gripper
after opening the jaws. Once the fingers let go of an unseated cable, the
gripper could no longer steer the part laterally, leaving the tilted cap
resting loosely on the socket rim; pressing straight down with closed empty
jaws failed cap re-detection (\texttt{ncc < 0.88}) in three runs and hit a
$4.5$\,N overload check against the tilted housing in five
(Figure~\ref{fig:qualitative}b). By contrast, \ours{} completed all 10/10
unseen runs cleanly and seated 4/10 connectors flush. Offline force screening
prevented false contact stops in \code{place} (where $0.38$\,N mid-air cable
fluctuations crossed the $0.22$\,N empty-gripper threshold), keeping the
feed-forward pipeline intact led the agent to hold a $0.04$\,rad forward pitch
while the cable remained gripped, and side close-ups taken after retreat
isolated out-of-plane \emph{ribbon springback} on the remaining six runs rather
than obscuring it behind software crashes.

\subsection{Real-robot deployments}
\label{sec:real}
\subsubsection*{Platform and minimal-intervention protocol}
\begin{figure}[!htb]
\centering
\includegraphics[width=\linewidth]{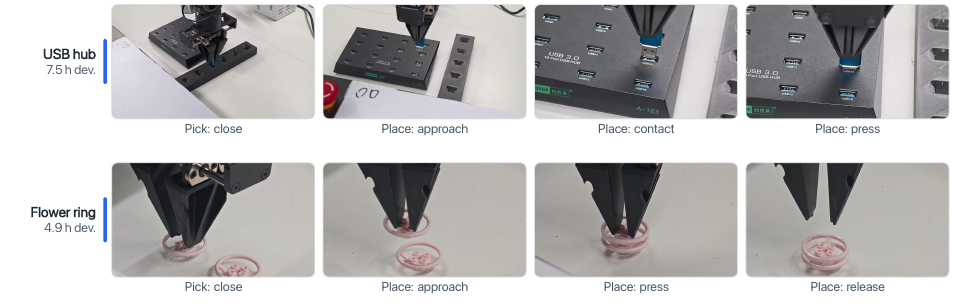}
\caption{Hardware rollouts on the Dexmal Mint arm across two tasks. Top: USB
insertion into an unfixed 16-port hub using wrist LoFTR anchors and motor
currents. Bottom: stacking two flower-block rings with a $90^\circ$ crossbar
orientation offset and verifying clutch engagement via a 20\,mm proof lift
before release.}
\label{fig:real}
\end{figure}

Simulation still idealizes camera optics, rigid contact, and actuator tracking.
To test whether the same autonomous workflow holds up under real-world physical
noise (ambient glare, joint backlash, uncalibrated motor-current ripple, and
unbolted desktop fixtures that slide if nudged off-center), we ran \ours{}
directly on a six-axis Dexmal Mint arm equipped with a parallel gripper, wrist
stereo cameras, two external debug cameras, and motor-current torque estimation
alone (Figures~\ref{fig:tasks}c--d and~\ref{fig:real}). In roughly half a
workday per task (4.9\,h and 7.5\,h of active work), the agent built standalone
controllers for two desktop assemblies. Across both deployments, a human
operator wrote zero code, tuned zero gains, and recorded zero demonstrations,
stepping in only to slide or unsnap unbolted parts between runs and answer brief
task questions.

\begin{table}[!htb]
\caption{Programs synthesized from \ours{} on the physical Dexmal Mint arm with zero human code edits.}
\label{tab:real_program}
\otoprule
\begin{programcol}{USB hub insertion (7.5\,h active dev.)}
\module{Perception}{LoFTR + RANSAC 3D anchors}
\module{Calibration}{taught wrist-stereo Jacobians}
\prule{\lightrulewidth}
\begin{stagetable}
\textbf{Pick} & \textit{Begin} & move to the stand \\
 & \textit{Approach} & servo on the drive face \\
 & \textit{Contact} & align by vision at the grasp height \\
 & \textit{Close} & close on the drive \\
 & \textit{Lift} & raise the drive \\
\midrule
\textbf{Place} & \textit{Begin} & carry over the hub \\
 & \textit{Approach} & servo on the visible hub face \\
 & \textit{Contact} & descend at 1\,mm/s until 5\,N \\
 & \textit{Press} & press at 1\,mm/s until 15\,N \\
 & \textit{Release} & open and retreat \\
\end{stagetable}
\end{programcol}\hfill
\begin{programcol}{Flower-ring stacking (4.9\,h active dev.)}
\module{Perception}{SAM~3 + dual-arc rim \& spoke fit}
\module{Calibration}{hub/rim Jacobians + $90^\circ$ spoke offset}
\prule{\lightrulewidth}
\begin{stagetable}
\textbf{Pick} & \textit{Begin} & scan both rings, move 6\,mm above \\
 & \textit{Approach} & servo on the source hub \\
 & \textit{Contact} & confirm 3 aligned frames, descend \\
 & \textit{Close} & close on the two stud columns \\
 & \textit{Lift} & raise and pass 14\,mm carry check \\
\midrule
\textbf{Place} & \textit{Begin} & align spoke to $90^\circ$, re-verify \\
 & \textit{Approach} & move 4\,mm above base ring \\
 & \textit{Contact} & servo on visible outer rim arcs \\
 & \textit{Press} & step 2.38\,mm with rim feedback \\
 & \textit{Release} & 20\,mm proof lift, return, open \\
\end{stagetable}
\end{programcol}
\obottomrule
\end{table}

\subsubsection*{USB hub insertion}
In the first hardware task (Table~\ref{tab:real_program}, left), the arm picks
an upright USB drive from a loose 3D-printed stand and inserts it into an
unbolted 16-port hub on the desk. Because the drive body hides the target USB-A
slot during descent and neither fixture is bolted down, off-center contact or
excessive pressing force easily slides or tips the hub. Over 7\,h 31\,min of active work (25 iterations and 20 full rollouts;
63.22M tokens, 2.65M uncached), the agent handled port occlusion by matching
LoFTR~\cite{sun2021loftr} features across the hub's exposed top face and
triangulating RANSAC-filtered 3D anchors (0.28\,mm held-out planar error). Once
two consecutive frames converged within 0.5\,mm and $0.5^\circ$ at entry,
camera queries stopped and calibrated motor-current wrenches took over,
descending at 1\,mm/s to a $5$\,N touch-down and stopping the press past
$15$\,N so the loose hub stayed upright (53\,s standalone rollout, zero runtime
LLM calls; Figure~\ref{fig:real}, top).

\subsubsection*{Flower-block ring stacking}
The second hardware task stacks two small 16\,mm flower-block rings
(Table~\ref{tab:real_program}, right) over 4.9\,h and 44 iterations (291.51M
tokens, 2.28M uncached). Unlike a round peg, the rings interlock only when their
internal crossbars meet at $90^\circ$; if rotated off $90^\circ$, the studs jam
on top of the lower crossbar and produce a motor-current rise during pressing
that looks just like a valid snap-fit. Because motor current alone could not
tell a jam from engagement, the agent added active mechanical checks at both
phase boundaries: a $14$\,mm lateral carry check after lift confirmed in stereo
that the ring moved with the fingers, and a $20$\,mm \emph{proof lift} before
opening the gripper pulled upward on the top ring to verify that the mated
lower ring rose off the desk with it (Figure~\ref{fig:real}, bottom). Comparing pre-press stereo
frames between passed proof lifts and jams showed that planar centering was
already within a third of a millimeter while jams came from several degrees of
crossbar yaw error. Re-verifying spoke orientation before and after wrist
rotation tightened yaw error below $1^\circ$ and passed the proof lift reliably
(3.6\,h in); with that automated check guarding against regressions, final
iterations trimmed scan and servo waits to cut net cycle time by 73\% (from
159.7\,s to 42.6\,s).

\subsection{Hallucination and ambiguity across sessions}
\label{sec:discussion}
Stepping back across all four tasks shows that \scratch{} did not stall for
lack of coding effort; it stalled because standard software-debugging habits
leave physical hallucination and diagnostic ambiguity unchecked:

\paragraph{Hallucinating uncalibrated geometry and single-run assertions.}
Given an empty directory, the agent repeatedly wrote mathematically nontrivial
code around unverified assumptions about the robot cell: projecting brick masks
through a single oblique camera onto a flat plane, fitting 2D housing
homographies over a recessed phone slot, and rotating wrist observations
analytically without the $16.3$\,cm camera-to-TCP lever arm. At the same time,
carrying over fast-fail habits from deterministic repositories, it turned rough
guesses and feature values observed on only a handful of runs into 10--17 hard
\texttt{assert} and \texttt{raise} gates per script. Under continuous scene
variations in shadows, cable bending, and brief arm settling, uncalibrated
geometry accumulated millimeter biases while guessed cutoffs shrank the set of
survivable trajectories, causing all 14 unseen baseline aborts, blocking
close-up recovery before the arm could move, and mistaking wrist-camera settling
for brick drift. Offline-calibrated four-axis Jacobians, per-phase measured
force bounds, and \code{None} retries replace both forms of hallucination with
measured cell behavior.

\paragraph{Ambiguity from brittle cues, occluded seams, and monolithic rollouts.}
Even on GPU-equipped hosts, \scratch{} defaulted to zero-setup OpenCV color
ratios, $4\times 9$ grayscale strips, and direct socket detection to get an
initial script running quickly, then spent hours writing subpixel hull fits,
threshold sweeps, and pin-row peak counters as shadows, glare, and approaching
fingers made raw pixel cues ambiguous and locked grasp visibility against flat
seating. Worse, in a 30--40\,s monolithic script where wrist views are blocked
at full depth and jamming currents mimic a valid snap-fit, a tilted part at the
end of a run (or noisy four-seed pass counts) could not reveal which stage
introduced a half-millimeter error. Unable to localize the fault, \scratch{}
complicated control flow instead: appending open-loop preload grids, coupling
grasp-height edits to seating fixes, and opening the gripper on a loose
connector to press it down again with empty jaws. Isolating \code{pick} and
\code{place} into feed-forward stages over pretrained features on unoccluded
landmarks, while checking outcomes via third-person close-ups or active
mechanical tests (such as the flower ring's $20$\,mm proof lift), turns each
trial into clear stage-level feedback.

\paragraph{How hallucination and ambiguity reinforce each other.}
Candidate v0.38 on the ribbon cable shows why removing only one root cause falls
short: \scratch{} independently introduced visible fixture anchors
(\code{phone\_anchor.py}) to escape socket occlusion, yet estimated the
anchor-to-socket offset online from its own parallax-biased SIFT detector (a
geometric hallucination) and abandoned the module after one noisy four-seed
batch returned zero passes (diagnostic ambiguity). Proven stage and perception
structure (Principle~1) and calibrated physical measurements (Principle~2) must
work together: pretrained features on unoccluded landmarks stay stable across
scenes so offline Jacobians hold, while offline teaching and unambiguous
physical checks prevent valid structural ideas from being corrupted or
discarded.

\section{Discussion and Future Directions}
\label{sec:limitations}
Where is the ceiling of Code-as-Policies, and how far can autonomous code
synthesis scale across richer physical tasks? Our results suggest that for a
wide range of contact-rich assemblies, restricting an agent to proven methods
and calibrated data does not hold it back; it is what lets multi-turn coding
converge. Although demonstrated here on four-axis pick-and-insert tasks, the
same feed-forward pipeline and offline calibration recipe extend naturally to
six-axis compliant contact: replacing axial pressing with torque-limited
rotation or tangential force tracking brings screw fastening, latch and door
operation~\cite{tan2026forca}, snap-fits, and surface wiping under the same
framework. Standalone zero-LLM controllers built in \ours{} can also serve as
reliable low-level skills for long-horizon task
planners~\cite{kaelbling2011tamp,liang2022cap,fu2026capx}, be re-calibrated in
minutes when camera mounts shift~\cite{hwang2026vaa}, or collect verified
contact trajectories~\cite{zhou2025autoeval} for training generalist visuomotor
policies~\cite{black2024pi0,kim2024openvla}.

Open questions remain as tasks grow more complex. Each condition here reflects
one continuous session evaluated on ten unseen simulation seeds, and our
hardware studies demonstrate end-to-end controller synthesis rather than
from-scratch hardware baselines or multi-seed pass rates. Calibrating four axes
around rigid references also leaves rich in-hand deformation unmodeled, and
unsnapping mated parts between hardware runs still required a human hand.
Pairing six-axis compliant stages with simple reset
fixtures~\cite{xiao2026enpire} and multi-session variance studies is a natural
next step toward fully unattended policy generation.

\section{Conclusion}
Reliable Code-as-Policies synthesis for contact-rich manipulation requires
curbing physical hallucination and diagnostic ambiguity through two practical
principles: \emph{use only proven methods} (a fixed feed-forward stage pipeline
and pretrained deep vision models) and \emph{use only calibrated data}
(offline-verified alignment references and vision-to-motion Jacobians,
per-phase calibrated force limits, and zero uncalibrated runtime assertions). Built on both principles and paired with independent physical
verification alongside minimal runtime sensing, \ours{} brings manipulation
engineering close to \emph{Token-to-Demo}. Across simulation and physical
hardware without a wrist F/T sensor, it raised unseen brick success from 6/10
to 10/10 in 58\% less active time, lifted flexible-connector insertion from
0/10 to 4/10 in 75\% fewer rollouts, and turned token budgets into standalone
real-robot task demos in roughly half a workday per task with minimal human
intervention.

\paragraph{Code availability.} Source code is available at
{\small\url{https://github.com/dexmal/Auto-Insert}}.

\bibliographystyle{plain}
\bibliography{references}

\end{document}